\documentclass[conference]{IEEEtran}
\IEEEoverridecommandlockouts

\usepackage{cite}
\usepackage{amsmath,amssymb,amsfonts}
\usepackage{algorithmic}
\usepackage{graphicx}
\usepackage{textcomp}
\usepackage{jabbrv}
\usepackage{booktabs}
\usepackage{xcolor}
\def\BibTeX{{\rm B\kern-.05em{\sc i\kern-.025em b}\kern-.08em
    T\kern-.1667em\lower.7ex\hbox{E}\kern-.125emX}}
\begin{document}
\bstctlcite{bstcontrol}
\makeatletter
\newcommand{\AND}{%
  \end{@IEEEauthorhalign}
  \hfill\mbox{}\par
  \mbox{}\hfill\begin{@IEEEauthorhalign}
}
\makeatother

\title{Temporal Processing with Delays in Spiking Neural Networks for Intracortical Phoneme Decoding \\
\thanks{This work was partly supported by the Institute of Information \& Communications Technology Planning \& Evaluation (IITP) grant funded by the Korea government (MSIT) (No. RS-2019-II190079, Artificial Intelligence Graduate School Program (Korea University)) and the National Research Foundation of Korea (NRF) grant funded by the Korea government (MSIT) (No. RS-2026-25608054, Development of Agentic Brain-To-Speech Technology Based on a Neural Foundation Model).}}

\author{
\IEEEauthorblockN{Aleksandra Wisniewska}
\IEEEauthorblockA{\textit{Dept. of Artificial Intelligence}\\
\textit{Korea University}\\
Seoul, Republic of Korea\\
awisniewska@korea.ac.kr}
\and
\IEEEauthorblockN{Jun-Young Kim}
\IEEEauthorblockA{\textit{Dept. of Artificial Intelligence}\\
\textit{Korea University}\\
Seoul, Republic of Korea\\
j\_y\_kim@korea.ac.kr}
\AND
\IEEEauthorblockN{Seo-Hyun Lee}
\IEEEauthorblockA{\textit{Dept. of Artificial Intelligence}\\
\textit{Korea University}\\
Seoul, Republic of Korea\\
seohyunlee@korea.ac.kr}
\and
\IEEEauthorblockN{Seong-Whan Lee}
\IEEEauthorblockA{\textit{Dept. of Artificial Intelligence}\\
\textit{Korea University}\\
Seoul, Republic of Korea\\
sw.lee@korea.ac.kr}
}

\maketitle

\begin{abstract}
Spiking neural networks (SNNs) have recently shown promising results for efficient intracortical phoneme decoding, with connection delays improving performance under constrained model capacity. However, the mechanisms through which these delays contribute to phoneme decoding remain unclear. In this work, we investigate how connection delays affect temporal information processing and phoneme decoding across three independent participants. We examine how much historical neural information is retained in hidden representations and how phoneme decodability evolves relative to estimated emissions under the connectionist temporal classification (CTC) objective. Our results show that delays substantially reduce phoneme error rates across all three participants, with relative reductions ranging from 9.9~\% to 27.4~\%. Furthermore, delayed SNNs retain more recoverable information about past neural activity and exhibit higher phoneme decodability before the corresponding CTC emission. These findings suggest that synaptic delays help preserve temporally distributed neural information relevant to phoneme discrimination, providing insight into their contribution to intracortical speech decoding.\end{abstract}

\begin{IEEEkeywords}
brain-computer interfaces, intracortical speech decoding, spiking neural networks, synaptic delays, temporal information processing
\end{IEEEkeywords}

\section{INTRODUCTION}

Computational analysis of brain activity can identify patterns associated with clinical conditions~\cite{yu2019weighted,zhao2020diagnosis}. A better understanding of brain function, together with the needs of patients, has motivated the development of assistive human--machine interfaces that allow people to interact with and control external devices~\cite{wolpaw2002brain,lee2006gesture,jeong2022competition}. Brain--computer interfaces (BCIs) use neural activity to offer new possibilities for restoring lost motor and communication functions. Speech BCIs aim to restore communication by decoding speech-related neural activity~\cite{silva2024speech,lee2021decoding,ahn2023multiscale}. Recent work has advanced both speech decoding and voice reconstruction from neural activity~\cite{willett2023highperformance,card2024accurate,lee2023voicereconstruction}. However, computational efficiency, memory, and processing speed remain important considerations for portable brain-to-speech systems~\cite{yik2025neurobench,silva2024speech,kim2021fregan}. In this context, spiking neural networks (SNNs) are a promising energy-efficient alternative to conventional neural networks, with recent work extending their use to intracortical phoneme decoding~\cite{wisniewska2026efficient}.

\begin{figure}
    \centering
    \includegraphics[width=1\linewidth]{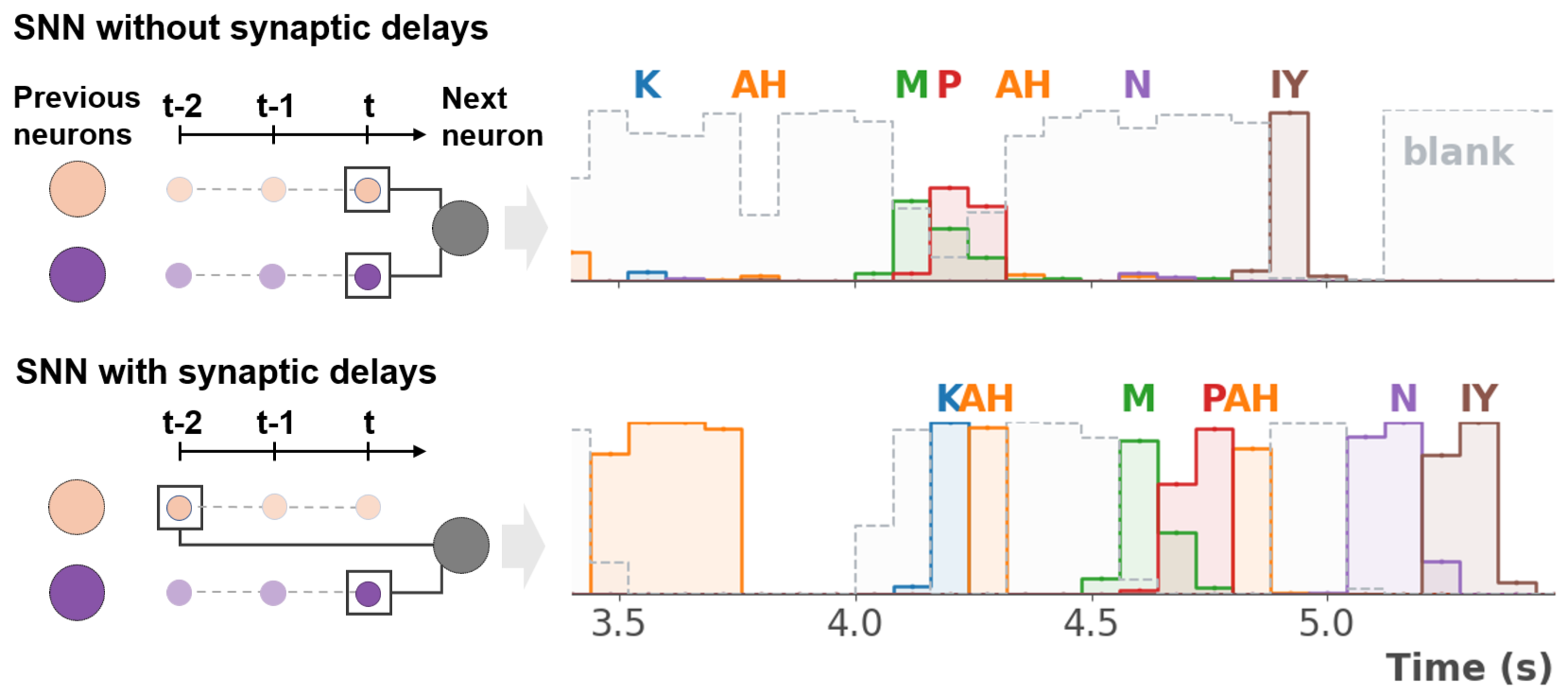}
    \caption{Conceptual illustration of synaptic delays in SNN-based phoneme decoding. Delays (bottom) incorporate spikes from earlier time steps, providing additional temporal context that may influence CTC phoneme predictions.
}
    \label{fig:conceptual}
\end{figure}

Despite their computational advantages, conventional SNNs may be less effective at capturing temporal dependencies than recurrent, convolutional, or attention-based architectures. Although leaky integrate-and-fire (LIF) neurons integrate information over time, their dynamics may be insufficient to capture complex temporal patterns associated with speech production~\cite{gerstner2002spikinglif}. To address this limitation, previous studies have explored synaptic delays, inspired by transmission of signals in biological neural circuits~\cite{izhikevich2007dynamical, hammouamri2023learningdelays}. Such delays allow information from previous timesteps to be integrated within the network, improving performance on temporal processing tasks (Fig.~\ref{fig:conceptual}). However, the mechanisms through which delays contribute to improved phoneme decoding remain unclear.

In this work, we investigate the role of connection delays in SNN-based intracortical phoneme decoding. Building upon a recently proposed fixed-delay SNN architecture, we extend the original evaluation to recordings from two additional participants. We first evaluate the effect of connection delays on phoneme decoding performance under weak supervision, using connectionist temporal classification (CTC), which allows training from phoneme sequences without frame-wise annotations~\cite{graves2006connectionist,lee2022hierspeech, lee2025hierspeechpp}. We then investigate the mechanisms underlying these improvements by examining how delays affect the retention of past neural activity in hidden representations. Finally, we examine how delays influence phoneme representations under the CTC objective by analyzing the temporal evolution of phoneme decodability relative to each token's estimated CTC emission.

\section{METHODS}

\subsection{Datasets}

We evaluate on three intracortical attempted-speech datasets recorded from participants T12, T15, and T17, comprising 24, 45, and 9 recording sessions, respectively~\cite{willett2023highperformance, card2024accurate, jude2026decoding}. Neural recordings are preprocessed following the original studies. Threshold crossings and spike-band power are extracted in 20-ms bins, yielding 512-dimensional feature vectors.

\subsection{Spiking Neural Network}

We adopt a previously proposed SNN architecture developed for efficient intracortical phoneme decoding~\cite{wisniewska2026efficient}. Input neural activity undergoes temporal patching and projection into hidden representations, which are then processed through a series of residual spiking blocks. Within each block, representations are transformed into spikes by a layer of LIF neurons. When delays are enabled, the resulting spikes pass through a delay layer that assigns each connection a fixed delay sampled uniformly at random from a predefined set. The block outputs undergo batch normalization and dropout before being added to the block inputs through residual connections. Finally, a readout layer produces phoneme logits, and the network is trained using the CTC objective.

To assess the contribution of synaptic delays, we compare SNNs with and without delays, following the configurations described in~\cite{wisniewska2026efficient}. Both configurations share the same underlying architecture and comparable parameter budgets, while allowing differences in hyperparameters selected through validation. The delay range for each dataset was selected through a lag ablation, evaluating changes in validation phoneme error rate (PER) as additional lags were progressively introduced, as shown in Fig.~\ref{fig:temporal_horizon}. Based on these results, maximum lags of 7, 6, and 4 were selected for T15, T12, and T17, respectively.

For T15, we adopt the hyperparameters reported for the 2M-parameter model in~\cite{wisniewska2026efficient}. For T12 and T17, we independently optimize hyperparameters of the delay and no-delay models using Optuna, selecting the best configurations based on validation performance~\cite{optuna2019}. All models are constrained to the same 2M-parameter budget, excluding session-specific parameters. Hyperparameters relevant for temporal processing are summarized in Table~\ref{tab:hyperparameters}. During optimization, all configurations converged to four SNN blocks with 512 hidden units.

\begin{table}[t]
\centering
\caption{Model configurations across participants.}
\label{tab:hyperparameters}
\scriptsize
\setlength{\tabcolsep}{2pt}
\begin{tabular*}{\columnwidth}{@{\extracolsep{\fill}}llccccc@{}}
\toprule
Data & Model & Params & Patch & Stride & $\tau$ & Delays \\
     &       & (M) & (bins/ms) & (bins/ms) & (steps) & (steps/ms) \\
\midrule
T12 & No delay & 1.6 & 10/200 & 4/80 & 5.229 & 0 \\
    & Delay    & 1.6 & 4/80   & 4/80 & 1.216 & 0--6/480 \\
\midrule
T15 & No delay & 1.6 & 6/120 & 4/80 & 5.211 & 0 \\
    & Delay    & 1.6 & 6/120 & 4/80 & 3.814 & 0--7/560 \\
\midrule
T17 & No delay & 1.6 & 6/120 & 4/80 & 6.859 & 0 \\
    & Delay    & 1.6 & 4/80  & 4/80 & 8.919 & 0--4/320 \\
\bottomrule
\end{tabular*}

\vspace{3pt}
\begin{minipage}{\columnwidth}
\raggedright
\scriptsize
Parameter counts exclude session-specific transformations. $\tau$ denotes LIF membrane time constant.
\end{minipage}
\end{table}

\begin{figure}
    \centering
    \includegraphics[width=1\linewidth]{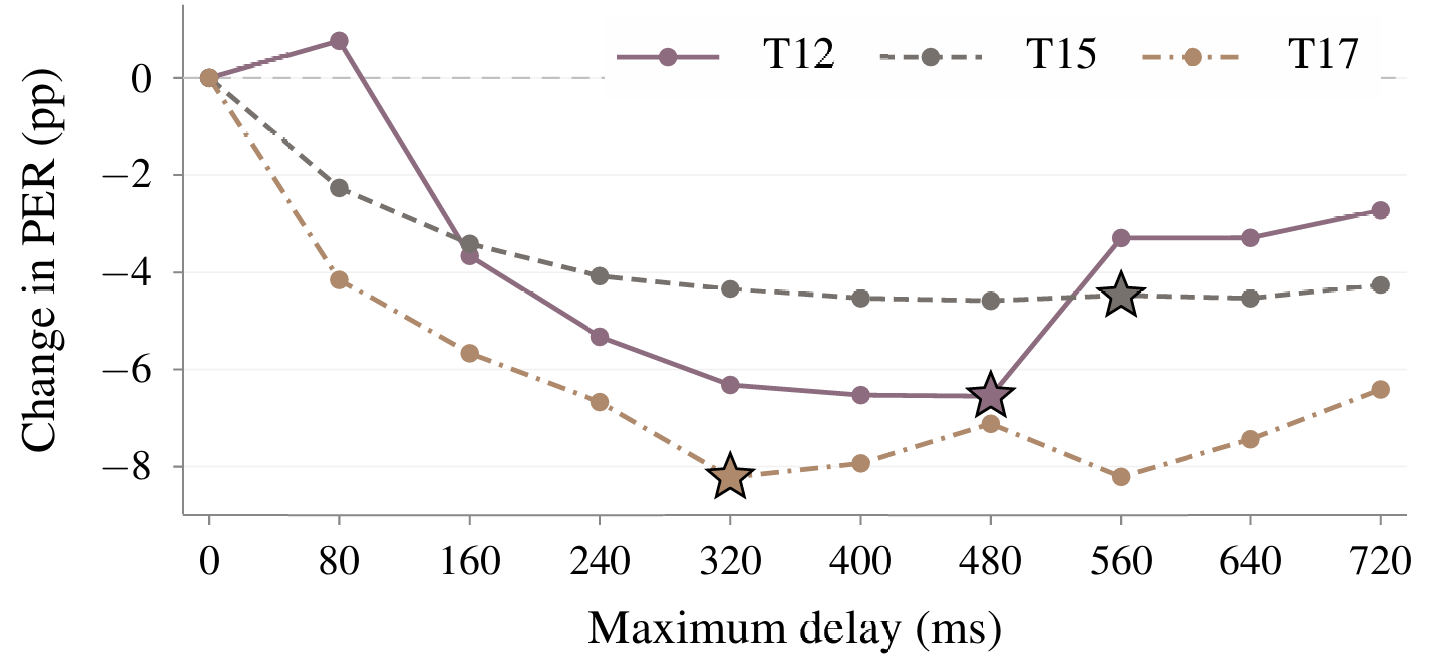}
    \caption{Change in PER relative to the no-delay baseline as a function of maximum delay. Stars mark the lag selected. pp denotes percentage points.}
    \label{fig:temporal_horizon}
\end{figure}

\subsection{Experimental Setup}

We employ five-fold, session-stratified evaluation, partitioning trials within each session into training, validation, and test sets at a 3:1:1 ratio, with the test partition rotating across folds. For each fold, a single decoder is jointly trained across sessions with session-specific affine transformations~\cite{willett2023highperformance, card2024accurate}. Model selection is based on validation performance averaged across sessions. Edit-based error rates are commonly used to evaluate speech sequences at the phoneme, character, or word level~\cite{willett2023highperformance, choi2023diffhiervc, choi2024dddmvc}. Phoneme decoding performance is measured using PER, defined as the sum of substitutions, deletions, and insertions divided by the number of reference phonemes. For each fold, participant-level PER is computed across all sessions. Results report the mean ± SD across folds.

To assess temporal information retention, we train ridge-regression probes to reconstruct past neural activity from frozen SNN representations in 80-ms increments. Representations are extracted before the SNN core and after the final spiking block. A baseline probe uses the two most recent neural frames, while the full probe also incorporates the hidden representations. Information retention is quantified by the incremental explained variance ($\Delta R^2$) on trial-disjoint test data, using identical samples across models. The 95~\% confidence intervals are estimated through trial-level bootstrapping.

\begin{figure*}[t]
    \centering
    \includegraphics[width=\textwidth]{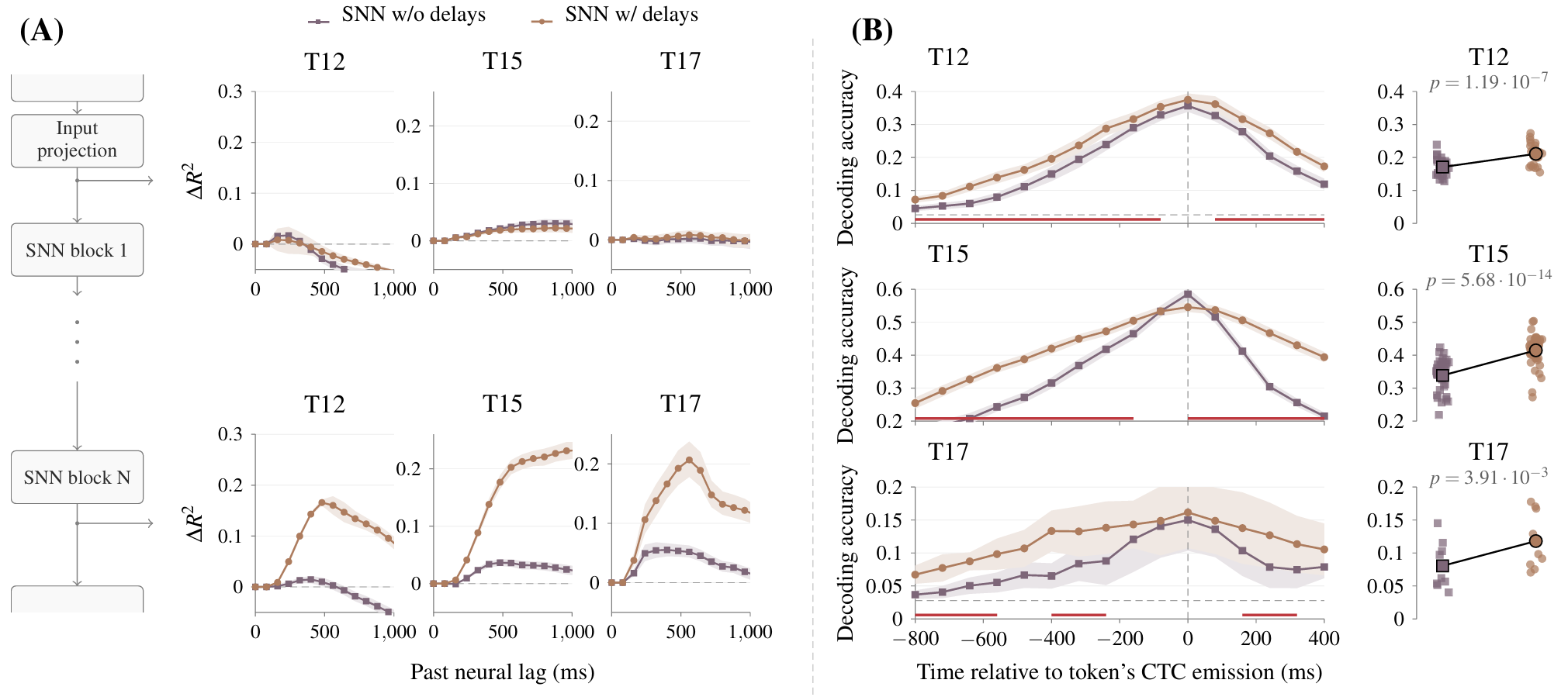}
    \vspace{-10pt}
    \caption{Temporal information in SNN representations. (A) Incremental held-out \(\Delta R^2\) for decoding past neural activity before the first and after the final SNN block. (B) Phoneme-decoding accuracy aligned to CTC emission; side plots summarize paired temporal-decoding performance. Shading denotes 95~\% confidence intervals, and red bars indicate FDR-corrected significance (\(q<0.05\)).}
    \label{fig:temporal_analysis}
    \vspace{-4pt}
\end{figure*}

Finally, we examine phoneme decodability relative to CTC emissions using frozen SNNs. Each reference phoneme is aligned to its model-specific emission center, estimated from transcript-conditioned CTC forward–backward posteriors. Linear probes predict phoneme identity from final-block representations at 80-ms intervals within a window of $-800$ to $+400$ ms relative to emission. Decoding accuracy is evaluated using five-fold session-disjoint cross-validation and averaged equally across phonemes and sessions.

\section{RESULTS AND DISCUSSION}

The benefits of synaptic delays were previously demonstrated in T15. Here, we extend the evaluation to T12 and T17, to investigate whether the improvements generalize across participants with different neural recording characteristics and decoding difficulty. Table~\ref{tab:delay_comparison} compares the PERs of SNNs sharing the same underlying architecture with and without delays, averaged across recording sessions.

Introducing delays reduces mean PER across all three datasets, with performance evaluated over five session-stratified splits. On T12, the delayed SNN achieves a PER of 0.3129, compared with 0.3749 without delays. Similarly, on T15, PER decreases from 0.1700 to 0.1235, while on T17, it decreases from 0.7290 to 0.6570. These results correspond to relative PER reductions of 16.5\%, 27.4\%, and 9.9\% for T12, T15, and T17, respectively. Despite differences in baseline decoding performance, all three datasets show improvements with delays, suggesting that access to explicitly delayed neural activity may improve phoneme decoding beyond the temporal integration provided by standard spiking neurons.

However, these improvements do not eliminate decoding errors, particularly for the T17 dataset. Despite a relative reduction of 9.9\%, the delayed SNN achieves a PER of 0.6570, substantially higher than those observed on T12 and T15. This suggests that although delays provide useful temporal context, their benefits remain constrained by the underlying difficulty of the decoding task and may depend on the characteristics of the neural activity. Nevertheless, the reduction in mean PER across the datasets provides further evidence that delays can benefit intracortical phoneme decoding.

\subsection{Temporal Information Retention}

\begin{table}[t]
\centering
\caption{Phoneme error rate (PER, mean $\pm$ SD) comparison across participants.}
\label{tab:delay_comparison}
\resizebox{\columnwidth}{!}{%
\begin{tabular}{lccc}
\toprule
Dataset & SNN w/ delays & SNN w/o delays & Rel. reduction \\
\midrule
T12 ($n=24$) & \textbf{0.3129 $\pm$ 0.0129} & 0.3749 $\pm$ 0.0010 & 16.5~\% \\
T15 ($n=45$) & \textbf{0.1235 $\pm$ 0.0037} & 0.1700 $\pm$ 0.0047 & 27.4~\% \\
T17 ($n=9$) & \textbf{0.6570 $\pm$ 0.0044} & 0.7290 $\pm$ 0.0020 & 9.9~\% \\
\bottomrule
\end{tabular}%
}
\end{table}

To understand how synaptic delays affect temporal processing, we investigate how much past neural activity can be recovered from current SNN representations. Synaptic delays explicitly introduce information from earlier time steps into the current neuronal input, allowing the network to integrate activity across time. To examine this effect, we compare the representations before the first SNN block and after the final SNN block using linear probing, as shown in Fig.~\ref{fig:temporal_analysis}A. Before the SNN blocks, relatively little information about past neural activity is recoverable. After passing through the network, the SNN without delays retains some historical information, which can be partly attributed to the temporal dynamics of LIF neurons. Specifically, the membrane potential integrates incoming activity while exponentially decaying toward its resting state. However, this information gradually diminishes. In contrast, SNNs with synaptic delays exhibit greater recoverability of past neural activity across all three participants. By explicitly propagating spikes from earlier time steps, synaptic delays provide additional pathways through which historical information contributes to current representations. 
The recoverability of past neural activity increases with lag and then declines, with the peak lag and rate of decline varying across datasets. These differences may reflect the combined effects of the available delay range, network depth, learned neuronal dynamics, and dataset-specific neural activity.

\subsection{Phoneme Decodability Prior to CTC Emission}

We next test whether delays improve the linear decodability of phoneme identity before each model’s estimated CTC emission. As shown in Fig.~\ref{fig:temporal_analysis}B, SNNs with delays exhibit substantially higher phoneme decoding accuracy before the estimated CTC emission across all three participants. For T12 and T15, the delayed SNN shows an increase in decoding accuracy several hundred milliseconds before emission, whereas the no-delay SNN reaches comparable accuracy only closer to the emission time. Despite greater variability in T17, a similar pattern is observed. Furthermore, the mean decoding accuracy over the pre-emission interval is substantially higher for SNNs with delays for all three participants. These results indicate that delays increase the amount of phoneme-related information that is linearly decodable from the hidden representations well before the model's corresponding CTC emission.

We hypothesize this improvement is related to the temporally extended nature of neural representations during speech production. Although speech is commonly represented as a sequence of discrete phonemes, the underlying neural activity evolves continuously, with articulatory planning and transitions between neighboring phonemes potentially overlapping in time. Previous studies have demonstrated anticipatory and context-dependent neural representations of speech~\cite{chartier2018encoding}. Consistent with these findings, our results suggest that phoneme-related information evolves over time rather than being confined to its emission. By explicitly incorporating historical neural activity into the current representation, delays may allow the decoder to better exploit these temporally distributed patterns, providing a potential explanation for the improved phoneme decoding performance.

\section{CONCLUSION}

In this work, we investigated how synaptic delays contribute to temporal information processing and phoneme decoding in SNNs. Delays consistently improved decoding performance across participants, increased the retention of historical neural information, and enhanced phoneme decodability before the estimated CTC emission. These findings provide insight into the role of delays in phoneme decoding and motivate further investigation of the underlying temporal mechanisms.

\bibliographystyle{jabbrv_IEEEtran}
\bibliography{refs_used_only}

\end{document}